\documentclass{article}
\PassOptionsToPackage{numbers,sort&compress}{natbib}
\usepackage[preprint]{icwm}
\usepackage[utf8]{inputenc}
\usepackage[T1]{fontenc}
\usepackage[colorlinks,linkcolor=black,citecolor=blue!45!black,urlcolor=blue!45!black]{hyperref}
\usepackage{url}
\usepackage{booktabs}
\usepackage{amsmath,amsfonts}
\usepackage{microtype}
\usepackage{xcolor}
\usepackage{graphicx}
\usepackage{tikz}
\usetikzlibrary{arrows.meta,calc}
\usepackage[capitalise,noabbrev]{cleveref}
\newcommand{\ree}{\mathrm{REE}}
\newcommand{\Jh}{\hat J}
\definecolor{cblue}{HTML}{257DE0}
\definecolor{corange}{HTML}{F47230}
\definecolor{cgrey}{HTML}{666666}

\title{Do Physical World Models Get Interventions Right?\\
Exact Counterfactual Tests in Fission and Fusion}

\author{%
  Bahumanya R G\\
  Department of Computer Science and Engineering (AI \& ML)\\
  R.V. College of Engineering\\
  Bengaluru, India
  \And
  Samrendra Roy \quad Kazuma Kobayashi\\
  Department of Nuclear, Plasma, and Radiological Engineering\\
  University of Illinois Urbana-Champaign\\
  Urbana, IL, USA
  \AND
  Syed Bahauddin Alam\thanks{Corresponding author: \texttt{alams@illinois.edu}}\\
  Department of Nuclear, Plasma, and Radiological Engineering and\\
  National Center for Supercomputing Applications\\
  University of Illinois Urbana-Champaign, Urbana, IL, USA
}

\begin{document}
\maketitle

\begin{abstract}
World models are often selected by forecast error on held-out trajectories, yet are used to predict what happens when
actions change. We test that second ability directly. Two physical simulators, a fission-reactor model and the TORAX
tokamak transport code, allow exact replay from any saved state, giving the true response to any completed
intervention. Across up to ten model families, forecast error and relative intervention-effect error rank models
identically for new sequences from the training distribution (Kendall $\tau_b=1.00$ on both simulators). For
single-step, sustained and out-of-range interventions, agreement falls to $\tau_b=0.47$--$0.64$, and the lowest
relative errors on sustained changes are 11\% and 26\%. Across scaling sweeps, median forecast error falls up to
fourfold while median sustained-effect error changes by under 12\%. Inside the training action box, model-guided search
finds errors 22--139 times larger than random training programmes on stable neural models at equal simulator budgets,
and an unsafeguarded planner breaks constraints on up to 40\% of plans (15\% for neural models). Using replay once more
to certify the planner itself, by selecting a constraint margin and action range on calibration tasks, cuts combined
violations (constraint breaks plus simulator failures) from 7.9\% to 1.0\% on the reactor and from 9.5\% to 5.7\% on
TORAX (completed-plan constraint breaks below 1\% on both, with about 5\% TORAX failures), at similar median regret to
action restriction alone, achieving a finite-sample 10\% risk certificate in 80 of 85 model--seed runs. Code and results
are released.
\end{abstract}

\section{Introduction}

An action-conditioned world model predicts how an environment responds to actions. Its practical use is to compare
courses of action that were never taken: a planner proposes a sequence, the model returns its consequences, and the
sequence with the best predicted outcome is executed \citep{ha2018world,hafner2019planet,hafner2020dreamer,chua2018pets}.
The quantity that matters for this use is the model's error on the \emph{difference} between two futures from the same
state. What is usually reported, and used to select models, is the error on a single future: the held-out continuation
of a logged trajectory.

The two errors can differ in either direction. When the response to an action is small compared with the state, a model
can forecast well while predicting almost none of the response. Conversely, an error shared by both futures cancels in
their difference, so a model can forecast poorly and still respond correctly. Whether they differ in practice is an
empirical question, and it is hard to answer with logged data, where the consequence of the action not taken is never
observed. Work on the mismatch between model accuracy and control performance \citep{lambert2020objective}, on model
exploitation in offline reinforcement learning \citep{yu2020mopo,kidambi2020morel,janner2019mbpo}, and recent
intervention benchmarks for video and driving models \citep{motamed2025physicsiq,zhang2026driving,jepafork2026} all
point at the gap. We study it in physical state-space models with exact simulator replay.

Physical simulators provide that ground truth: if the full state can be saved and restored, any intervention can be
applied at any state and its true consequence computed, as often as needed. We use two such systems from energy
research, where learned surrogates are being adopted for control \citep{citrin2024torax,mouchamps2025gymtorax,ignite2026,shi2026feedback}:
a fission-reactor model with xenon dynamics, and TORAX, a tokamak core-transport code \citep{citrin2024torax}. The two
systems differ in dynamics, state representation and control timescale, allowing the same audit to be tested across two
unrelated physical settings.

\paragraph{Contributions.}
\begin{enumerate}\itemsep1pt\topsep2pt
\item \textbf{An exact intervention audit of world models.} A protocol and a metric, the relative effect error, that
isolate a model's response to an intervention from its forecast, with a built-in reference (a model that ignores the
action scores exactly 1). We apply it to up to ten model families, five seeds each, on two physical simulators (\cref{sec:audit}).
\item \textbf{Forecast error ranks models identically only inside the training distribution.} Agreement between forecast
and effect rankings is perfect for in-range action sequences and weakens for single-step, sustained and out-of-range
interventions. Across scaling sweeps, median forecast error falls substantially while median sustained-effect error
changes little (\cref{sec:results}).
\item \textbf{Optimisers expose what random tests miss.} Targeted search inside the training action box finds errors
one to two orders of magnitude larger than random training programmes, and planning regret splits exactly into model
optimism, reference error and search gap (\cref{sec:search,sec:planning}).
\item \textbf{A certified planner.} Because every plan can be replayed, we calibrate the complete planning pipeline
rather than the model alone. Certified selection of a constraint margin and action range gives a per-model
finite-sample risk guarantee on both simulators (\cref{sec:fix}).
\end{enumerate}

\section{Related work}

\paragraph{Evaluating world models under intervention.} Benchmarks for video and embodied world models increasingly
probe physical and counterfactual consistency \citep{motamed2025physicsiq}; a recent survey of benchmarks for
embodied world models finds counterfactual capability to be almost unmeasured \citep{wmbenchsurvey2026}. The closest protocols to ours fork a
simulator state to score latent or driving models on the consequences of alternative actions
\citep{jepafork2026,zhang2026driving}. We apply the idea to state-space models of physical plants, across many
architectures and with a planner in the loop, and we separate the response from the forecast.

\paragraph{Forecast accuracy and control.} That one-step or held-out accuracy is a weak proxy for control performance
is known as objective mismatch \citep{lambert2020objective}, and a recent study reports it for magnetic control of a
tokamak \citep{shi2026feedback}. Our contribution is not the observation itself, but a controlled measurement with exact
ground truth and intervals of where it holds and where it does not.

\paragraph{Model exploitation and pessimism.} Planners and policies optimised inside a learned model drift to regions
where it is wrong in their favour \citep{janner2019mbpo,janner2022diffuser}. Offline model-based methods counter this
with uncertainty penalties \citep{yu2020mopo}, pessimistic termination \citep{kidambi2020morel} or ensembles
\citep{chua2018pets}. We include these as baselines and measure exploitation directly, since every plan is replayed.

\paragraph{Conformal prediction for planning.} Conformal prediction gives distribution-free sets under exchangeability
\citep{vovk2005algorithmic,lei2018distribution}, has been extended to covariate shift \citep{tibshirani2019conformal}
and used for prediction regions in planning \citep{lindemann2023safe}. Recent work calibrates world models under policy
change and builds conformal trust horizons \citep{cpwm2026,halt2026}. A planner's output is selected by the model and
is therefore not exchangeable with calibration rollouts; we measure the resulting loss of coverage and instead
calibrate the whole planning pipeline with Learn-then-Test \citep{angelopoulos2021ltt}, which requires executing
candidate plans, as a simulator allows.

\section{An exact intervention audit}
\label{sec:audit}

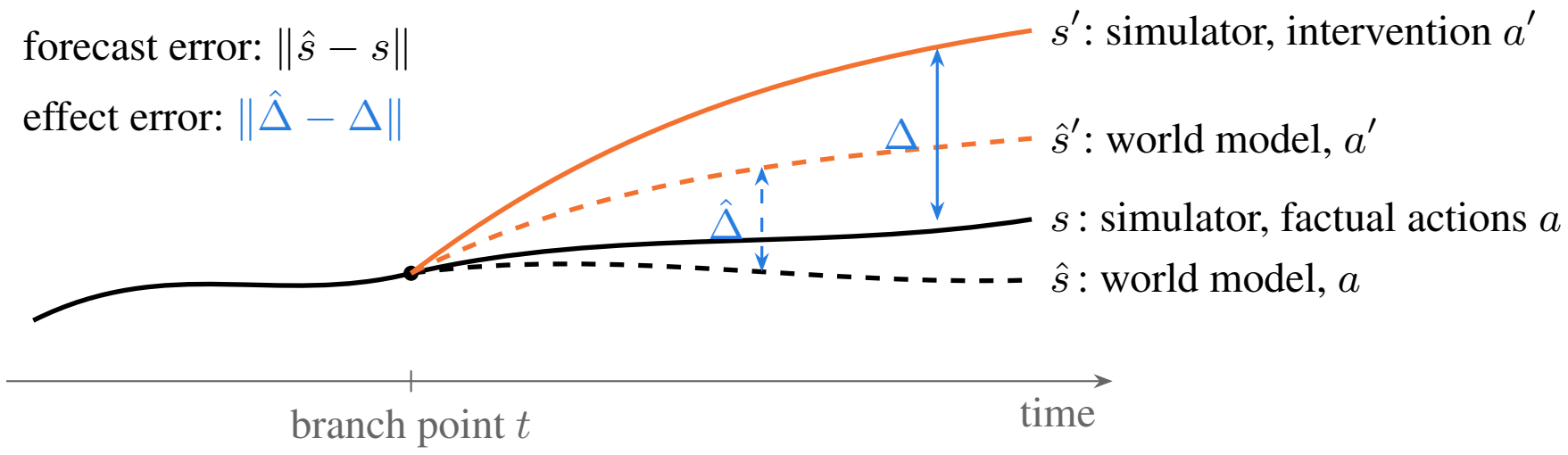
\begin{figure}[t]
\centering
\begin{tikzpicture}[x=1cm,y=1cm,>={Stealth[length=4pt]},font=\footnotesize]
  \draw[cgrey,line width=0.4pt,->] (0,0.55) -- (8.2,0.55) node[below left,cgrey] {time};
  \draw[cgrey,line width=0.4pt] (3,0.63) -- (3,0.47) node[below,cgrey] {branch point $t$};
  \draw[line width=1pt] (0.2,1.0) .. controls (1.2,1.5) and (2.0,1.1) .. (3,1.35);
  \fill (3,1.35) circle (1.6pt);
  \draw[line width=1pt] (3,1.35) .. controls (4.5,1.7) and (6,1.5) .. (7.6,1.75) node[right] {$s$\,: simulator, factual actions $a$};
  \draw[line width=1pt,dashed] (3,1.35) .. controls (4.5,1.55) and (6,1.25) .. (7.6,1.3) node[right] {$\hat s$\,: world model, $a$};
  \draw[corange,line width=1pt] (3,1.35) .. controls (4.5,2.5) and (6,2.9) .. (7.6,3.15) node[right,black] {$s'$: simulator, intervention $a'$};
  \draw[corange,line width=1pt,dashed] (3,1.35) .. controls (4.5,2.1) and (6,2.2) .. (7.6,2.35) node[right,black] {$\hat s'$: world model, $a'$};
  \draw[cblue,<->,line width=0.6pt] (6.9,1.74) -- (6.9,3.02) node[midway,left,cblue] {$\Delta$};
  \draw[cblue,<->,line width=0.6pt,dashed] (5.6,1.36) -- (5.6,2.14) node[midway,left,cblue] {$\hat\Delta$};
  \node[anchor=west,align=left] at (0.0,2.75) {forecast error: $\|\hat s-s\|$\\[3pt] effect error: \textcolor{cblue}{$\|\hat\Delta-\Delta\|$}};
\end{tikzpicture}
\caption{\textbf{The protocol.} At a state reached by a held-out trajectory, the simulator is re-run with the factual
actions and with an intervention, and the model is rolled out for both from the same context. Forecast error compares
one pair of curves; the effect error compares the two differences. A model that ignores the action has $\hat\Delta=0$
and $\ree=1$.}
\label{fig:protocol}
\end{figure}

\paragraph{Setting.} A simulator is a deterministic map $x_{t+1}=F(x_t,a_t)$ with observation $s_t=g(x_t)$. A world
model $M$ predicts $\hat s_{t+1:t+H}$ from $K$ past observations and actions and the next $H$ actions. A \emph{branch
point} is a state $x_t$ reached by a held-out trajectory. From it, the factual actions $a$ give the true future $s$ and
the model's $\hat s$. An intervention replaces them by $a'$; the simulator is re-run from the saved $x_t$, giving $s'$,
and the model is rolled out from the same context, giving $\hat s'$ (\cref{fig:protocol}). Because the simulator is
deterministic and its state is restored exactly, the counterfactual for this trajectory coincides with the
interventional query $\mathrm{do}(a')$ at $x_t$ \citep{pearl2009causality}; there is no noise to infer.

\paragraph{Metrics.} With $\Delta_h=s'_{t+h}-s_{t+h}$ the true effect at lead time $h$ and
$\hat\Delta_h=\hat s'_{t+h}-\hat s_{t+h}$ the predicted one, the \emph{relative effect error} is
\begin{equation}
\ree=\Big(\textstyle\sum\|\hat\Delta_h-\Delta_h\|^2\,\big/\,\sum\|\Delta_h\|^2\Big)^{1/2},
\label{eq:ree}
\end{equation}
with sums over branch points and lead times and each observation divided by its training standard deviation (details in
\cref{app:metrics}). The metric has two useful properties. First, it has a built-in reference: a model that ignores the
action scores exactly 1, and a score above 1 is worse than predicting no response. Second, it is distinct from forecast
error, because any error common to the factual and intervened rollouts cancels in $\hat\Delta-\Delta$. Forecast error is
the normalised root-mean-square error of $\hat s$ against $s$ over the same horizon.

\paragraph{Interventions.} Four kinds, varying both temporal structure and actuator range: a \emph{new sequence}
drawn from the training programme distribution (in range); a \emph{new sequence} from a wider distribution that leaves
the training action range (out of range); a \emph{single-step} change of one actuator, with later actions unchanged;
and a \emph{sustained} step of one actuator. Single and sustained changes come in graded magnitudes.

\paragraph{Simulators.} The \emph{fission reactor} is a point-kinetics model with six delayed-neutron groups,
iodine and xenon, and lumped fuel and coolant temperatures: 14 state variables, three actuators (control-rod speed,
coolant flow and inlet temperature), a 30\,s control interval. \emph{TORAX} \citep{citrin2024torax} is a tokamak
core-transport code, run in an ITER-hybrid ramp-up scenario with a neural transport model \citep{vandeplassche2020qlknn}: the observation is four
radial profiles on 25 points and eight scalars (108 values), with seven actuators (plasma current, heating power and
deposition, current-drive fraction, gas, pellets and pedestal density) at a 1\,s interval. Training data are random
programmes of holds and ramps within actuator rate limits: 10{,}000 trajectories of 160 steps for the reactor and
5{,}000 of 60 steps for TORAX, split nominally 70/5/12.5/12.5 into training, validation, calibration and test (yielding
1{,}260 and 626 test trajectories). Test branch points give 27{,}720 interventions for the reactor and 12{,}339
completed interventions for TORAX (181 of 12{,}520 did not complete in the simulator and are omitted).

\paragraph{Models.} Persistence and linear dynamics with control \citep{proctor2016dmdc} as references; a multi-step
MLP; a deep Koopman model \citep{lusch2018koopman}; probabilistic ensembles with MLP and GRU members
\citep{chua2018pets}; a recurrent state-space model \citep{hafner2019planet,hafner2020dreamer}; a causal transformer
\citep{vaswani2017attention}; and Fourier neural operators over time and, for TORAX, over the radial coordinate
\citep{li2021fno} (nine families on the reactor, ten on TORAX). The neural models have 0.14 to 5.1 million parameters
and are trained with five seeds (three in sweeps) under one protocol, with checkpoints selected on validation forecast
error. We keep this selection rule deliberately, because it is the standard practice under audit.

\section{Forecast error does not measure the response to interventions}
\label{sec:results}

\begin{figure}[t]
\centering
\includegraphics[width=\linewidth]{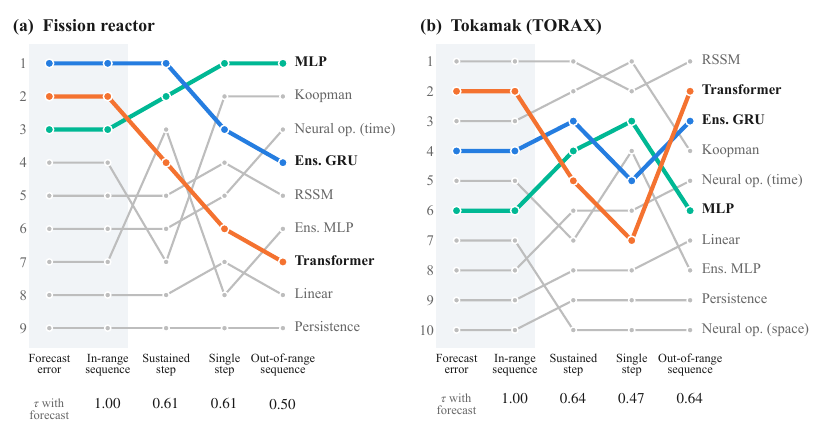}
\caption{\textbf{Forecast and in-range effect rankings coincide and diverge outside the training distribution.}
Model ranks (including persistence and linear references) by unrounded mean error; shading marks forecasting and
in-range sequences. Bottom row: Kendall $\tau_b$ against forecast rank (\cref{tab:rank}). Three models are coloured;
the transformer is second on forecast on both simulators and sixth or seventh on single-step changes.}
\label{fig:rank}
\end{figure}

\begin{table}[t]
\centering\small
\caption{\textbf{Forecast error and relative effect error} (in: new sequence in range; out: new sequence out of range;
single: single-step change; sust.: sustained step). Means over five seeds; best learned model in bold; ``div.'': the
rollout diverges on some seeds. Intervals are in the appendix tables (\cref{tab:models_ci_reactor,tab:models_ci_torax}).}
\label{tab:models}
\setlength{\tabcolsep}{4.2pt}
\begin{tabular}{@{}lrrrrr@{\hskip 14pt}rrrrr@{}}
\toprule
 & \multicolumn{5}{c}{\textbf{Fission reactor}} & \multicolumn{5}{c}{\textbf{Tokamak (TORAX)}} \\
\cmidrule(r{14pt}){2-6}\cmidrule{7-11}
 & & \multicolumn{4}{c}{Relative effect error} & & \multicolumn{4}{c}{Relative effect error} \\
\cmidrule(r{14pt}){3-6}\cmidrule{8-11}
Model & Fcst. & In & Out & Single & Sust. & Fcst. & In & Out & Single & Sust. \\
\midrule
Persistence & .616 & 1.00 & 1.00 & 1.00 & 1.00 & .682 & 1.00 & 1.00 & 1.00 & 1.00 \\
Linear (DMDc) & .054 & .098 & .131 & .154 & .523 & .255 & .477 & .563 & .687 & .721 \\
\addlinespace[2pt]
MLP & .0034 & .0049 & \textbf{.013} & \textbf{.020} & .132 & .034 & .056 & .369 & .380 & .386 \\
Deep Koopman & .0041 & .0062 & .024 & .023 & .159 & .033 & .052 & .245 & \textbf{.270} & .339 \\
Ensemble MLP & .049 & .066 & .047 & .373 & .132 & .034 & .055 & .963 & .397 & .488 \\
Ensemble GRU & \textbf{.0020} & \textbf{.0033} & .029 & .032 & \textbf{.107} & .034 & .053 & .242 & .425 & .342 \\
RSSM & .0053 & .0073 & .031 & .037 & .150 & \textbf{.026} & \textbf{.042} & \textbf{.226} & .320 & \textbf{.262} \\
Transformer & .0024 & .0033 & .050 & .106 & .144 & .029 & .048 & .231 & .596 & .402 \\
Neural operator (time) & .0061 & .012 & .025 & .053 & .154 & .043 & .073 & .249 & .448 & .443 \\
Neural operator (space) & -- & -- & -- & -- & -- & .037 & .059 & div. & div. & div. \\
\bottomrule
\end{tabular}

\end{table}

\paragraph{Inside the training distribution, forecast error is a faithful proxy.} For new action sequences drawn from
the training distribution, the ranking of models by effect error coincides with the ranking by forecast error:
$\tau_b=1.00$ on both simulators, with lower interval ends of 0.89 and 0.87 (\cref{fig:rank}, \cref{tab:rank}). Errors
are small in absolute terms too: the best models miss 0.3\% of the effect on the reactor and 4\% on TORAX
(\cref{tab:models}). For a world model that will only be queried with actions like those in its training data, held-out
forecast error is an adequate selection criterion.

\paragraph{Outside it, the rankings separate.} Agreement drops to $\tau_b=0.61$ (reactor) and $0.47$ (TORAX) for
single-step changes, $0.61$ and $0.64$ for sustained steps, and $0.50$ and $0.64$ for out-of-range sequences; on the
reactor the ranking by out-of-range counterfactual error agrees with the forecast ranking at only $\tau_b=0.22$
$[0.11,0.44]$. Every interval excludes 1. Excluding the persistence and linear references sharpens the drop: neural-only
$\tau_b$ stays $1.00$ in range on both simulators and falls to $0.14$--$0.43$ on the reactor and $0.29$--$0.64$ on
TORAX. Some reversals are substantial. The transformer has the second-lowest forecast error on both simulators yet ranks
seventh of nine learned models on TORAX single-step changes, where its effect error is 2.2 times the best
($0.596$ $[0.531,0.660]$ against $0.270$ $[0.248,0.296]$), and sixth of eight on the reactor. On the reactor the
ensemble GRU has the lowest forecast error and is fourth out of range, behind a plain MLP that is third on forecast.

\begin{table}[t]
\centering\small
\caption{\textbf{Agreement between the forecast ranking and other rankings}: Kendall $\tau_b$ across model families
with 95\% bootstrap intervals over test trajectories (or tasks) and seeds (1 = identical order). Planning rows exclude
persistence and use mean regret and total violations of the unsafeguarded planner.}
\label{tab:rank}
\begin{tabular}{@{}lcc@{}}
\toprule
Forecast error against \dots & Fission reactor & Tokamak (TORAX) \\
\midrule
effect error, new sequence, in range & $1.00$ {\scriptsize$[0.89,\,1.00]$} & $1.00$ {\scriptsize$[0.87,\,1.00]$} \\
effect error, new sequence, out of range & $0.50$ {\scriptsize$[0.22,\,0.50]$} & $0.64$ {\scriptsize$[0.51,\,0.73]$} \\
effect error, single-step change & $0.61$ {\scriptsize$[0.56,\,0.78]$} & $0.47$ {\scriptsize$[0.42,\,0.60]$} \\
effect error, sustained step & $0.61$ {\scriptsize$[0.39,\,0.78]$} & $0.64$ {\scriptsize$[0.56,\,0.73]$} \\
\addlinespace[3pt]
counterfactual error, out of range & $0.22$ {\scriptsize$[0.11,\,0.44]$} & $0.64$ {\scriptsize$[0.47,\,0.73]$} \\
planning regret & $0.43$ {\scriptsize$[0.29,\,0.64]$} & $0.44$ {\scriptsize$[-0.28,\,0.67]$} \\
constraint violations & $0.47$ {\scriptsize$[0.18,\,0.62]$} & $0.17$ {\scriptsize$[-0.17,\,0.59]$} \\
\bottomrule
\end{tabular}

\end{table}

\begin{figure}[t]
\centering
\includegraphics[width=\linewidth]{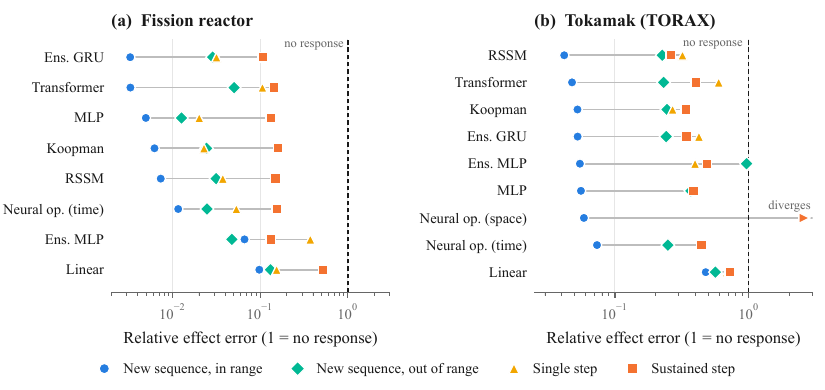}
\caption{\textbf{Relative effect error by intervention.} Models are ordered by forecast error (persistence omitted); the
dashed line marks zero predicted response ($\ree=1$). Shifted interventions yield much larger errors than in-range
sequences for nearly all models, and the spatial operator's three shifted scores lie off scale
(\cref{tab:models,tab:models_ci_reactor,tab:models_ci_torax}).}
\label{fig:ree}
\end{figure}

\paragraph{Magnitudes.} \Cref{fig:ree} shows the effect errors. Relative to the best in-range result, the lowest errors on
the other three interventions are 4--33$\times$ larger on the reactor and 5--6.5$\times$ on TORAX. Sustained steps
remain difficult (11--16\% REE on the reactor, 26--49\% across stable neural models on TORAX). On sustained steps,
neural models get the sign right for 98--100\% of components with standardised $|\Delta|>0.02$ and aggregate magnitude
nearly right (response gain 0.94--1.06 on the reactor, 0.89--1.14 on stable TORAX models); action ranking reaches
Spearman 0.96--1.00 (reactor) and 0.83--0.96 (TORAX). Residual error concentrates in larger perturbations and late lead
times: reactor ensemble GRU sustained REE rises from 0.006 to 0.132 across magnitudes and hits 0.179 at step 40 (0.140
to 0.268 for TORAX RSSM). Meanwhile, the spatial neural operator forecasts TORAX normally yet diverges under shifted
interventions on some seeds.

\begin{figure}[t]
\centering
\includegraphics[width=\linewidth]{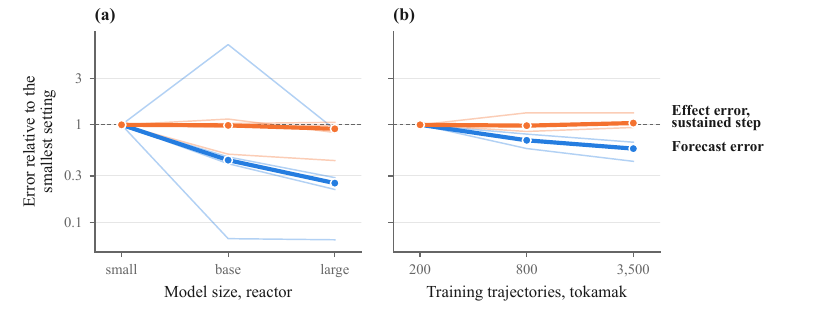}
\caption{\textbf{Forecast error improves more consistently with scale than sustained-effect error.} Within-model error
relative to the smallest setting (three seeds): thin lines are models (four reactor architectures in (a), three stable
TORAX architectures in (b), omitting the diverging spatial operator); thick lines are their median.}
\label{fig:scale}
\end{figure}

\paragraph{Forecast error improves more consistently with scale.} Scaling four reactor models from small to large gives
a median forecast-error ratio of 0.25 (4$\times$ reduction), and scaling TORAX data from 200 to 3{,}500 trajectories
across three stable models gives 0.57 (1.8$\times$); median sustained-effect ratios are 0.91 and 1.04 (within 12\%;
\cref{fig:scale}, \cref{tab:sweeps}). Individual models vary: reactor temporal-operator sustained error drops 57\% with
size, and MLP out-of-range counterfactual error falls from 0.031 to 0.012. Adding in-range sequence branches at matched
transitions yields no consistent gain (wide intervals). In a separate 4{,}000-trajectory partial-observation reactor
experiment, the transformer is the best forecaster (0.013) and worst out of range in counterfactual error (0.155 vs.\
0.051 for RSSM).

\section{Optimisers find the errors that random tests miss}
\label{sec:search}

Random interventions estimate typical error, whereas planners search for atypical sequences. Fixing the simulator
rollout budget per start state, we compare four strategies inside the training action box: smooth training programmes,
uniform piecewise-constant sequences, cross-entropy search on normalised rollout error, and the same search seeded from
maximum model disagreement (found at zero simulator cost \citep{roy2026search}).

\begin{figure}[t]
\centering
\includegraphics[width=\linewidth]{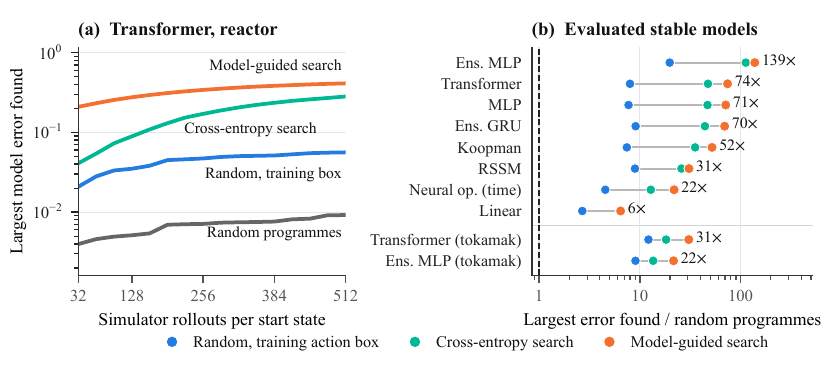}
\caption{\textbf{Worst-case search inside the training action box.} (a) Mean best-so-far normalised rollout error for
the reactor transformer. (b) Mean per-state, per-seed ratio to random training programmes at 512 rollouts on 40 reactor
states and 128 on 10 TORAX states (omitting the diverging spatial operator); labels give the guided ratio (74$\times$
exceeds the 45$\times$ ratio of panel-(a) endpoints because ratios are averaged per state).}
\label{fig:search}
\end{figure}

Guided search finds errors 22--139$\times$ larger than random training programmes across reactor neural models and
22--31$\times$ on the two stable models among the three searched on TORAX (\cref{fig:search}; the diverging spatial
operator is omitted); the linear model gains least (6$\times$). Uniform piecewise-constant sampling accounts for
3--20$\times$, and guided search further beats both random box sampling and unguided search at equal budget. The maxima
are lower bounds on worst-case error inside the training box; the ratios are fixed-budget comparisons.

\section{Planning: exploitation, measured and then bounded}
\label{sec:planning}

\paragraph{Tasks.} On the reactor, a task is a power manoeuvre: track a target power over 30 steps without exceeding
limits on power, its rate of change, hot-leg and fuel temperature. On TORAX, a task is to reach and hold target
electron-temperature and rotational-transform ($\iota=1/q$) profiles over 20 steps within limits on density, minimum
safety factor and internal inductance. $J(a)$ is the objective of an action sequence in the simulator (tracking cost plus
action smoothness and constraint penalty) and $\Jh_M(a)$ the same functional on the model's rollout (\cref{app:details}).
The planner is a cross-entropy search on $\Jh_M$; its plan $a_M$ is replayed in the simulator. An independently
constructed reference plan $a^\star$ comes from the simulator itself: a simulator-side cross-entropy search on the
reactor, and the hidden target-generating programme on TORAX.

\paragraph{An exact decomposition.} The regret against $a^\star$ splits into three terms with no remainder:
\begin{equation}
J(a_M)-J(a^\star)=\underbrace{J(a_M)-\Jh_M(a_M)}_{\text{Gap}}-\underbrace{\big(J(a^\star)-\Jh_M(a^\star)\big)}_{\text{Bias}}
+\underbrace{\Jh_M(a_M)-\Jh_M(a^\star)}_{\text{Opt}} .
\label{eq:decomp}
\end{equation}
Gap measures the model's optimism about the plan it selected; Bias measures the same signed prediction error at the
independently constructed reference $a^\star$, so $\text{Gap}-\text{Bias}$ measures excess optimism relative to
$a^\star$ (the optimiser's curse \citep{smith2006optimizer}). Opt is at most zero when the planner's plan scores at
least as well in the model as $a^\star$; a positive value indicates that the search budget or action parameterisation
fell short. \Cref{tab:plan} reports regret against the best known cost per task $J_{\text{best}}$, which adds the
reference correction $J(a^\star)-J_{\text{best}}$ (0.049 in mean on the reactor and 0 on TORAX; \cref{app:budget}).

The Opt term matters in practice. With small search budgets on the reactor, optimisation accounts for much of the
regret; on TORAX, restricting plans to four-step holds leaves mean Opt positive for the transformer and spatial
operator because targets change every step (\cref{fig:budget}, appendix). Under the final budgets, mean Opt is at or
below zero for every unsafeguarded model.

\begin{figure}[t]
\centering
\includegraphics[width=\linewidth]{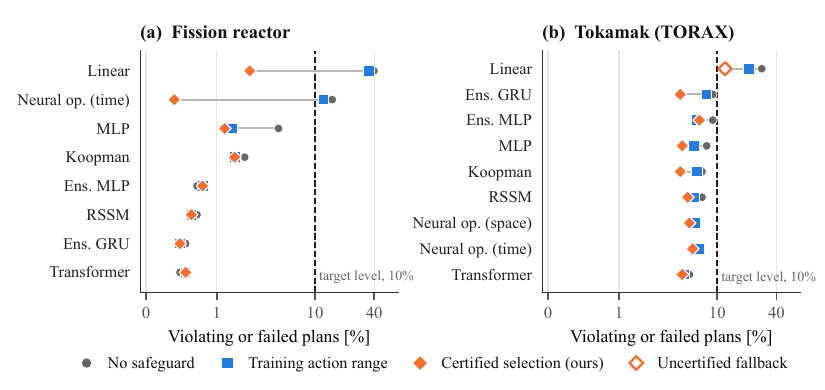}
\caption{\textbf{Violating or failed plans per model}, as a percentage of all test plans (linear below 1\%, log above;
reactor plans never fail, TORAX counts constraint breaks plus simulator failures). Coincident squares and diamonds
indicate training range with no margin. The dashed line marks the 10\% risk target; the hollow diamond denotes
uncertified fallback (linear TORAX, 12.0\%).}
\label{fig:plan}
\end{figure}

\paragraph{What exploitation costs.} At the final search budgets, typical plans are accurate: median regret is 0.028 on
the reactor and 0.023 on TORAX, whereas mean regret reaches 2.29 and 11.66 (against logged-programme costs of 5{,}113
and 113), reflecting a heavy upper tail. Without a safeguard, 7.9\% of reactor plans break a constraint in simulation
(exceeding 0.1 of the constraint scale; \cref{app:details}), rising to 39.8\% for the linear model and 15.0\% for the
temporal neural operator (\cref{fig:plan}). Neither forecast error ($\tau_b=0.43$ on the reactor, $0.44$ $[-0.28,0.67]$
on TORAX; \cref{tab:rank}) nor out-of-range effect error ($\tau_b=-0.07$ and $0.39$) reliably ranks downstream planning
regret, motivating direct calibration of the planner itself.

\subsection{Certifying the planner}
\label{sec:fix}

\paragraph{Why calibrating the model is not enough.} A split-conformal tube around the model's rollout covers the true
trajectory with probability at least $1-\alpha$ when the test rollout is exchangeable with the calibration rollouts
\citep{vovk2005algorithmic}. A plan is chosen by the model from many candidates, favouring sequences where the model errs
in the plan's favour. Replaying plans measures the gap directly (\cref{tab:coverage}): tubes calibrated to 90\% on an
equal mixture of in-range and out-of-range rollouts cover 97--100\% of random in-range rollouts and 80--82\% of
out-of-range ones, whereas on TORAX a fixed-width tube covers only 36\% of planner-selected trajectories (85\% for a
disagreement-scaled tube). On the reactor, the disagreement-scaled tube covers 99\% of plans but raises median regret
from 0.028 to 2.53 and violations from 7.9\% to 25.7\% (\cref{tab:plan}), because worst-case planning inside a wide
state-space tube is heavily conservative.

\paragraph{Certified selection.} Unlike logged data, a simulator lets us calibrate the planner itself. Consider a
finite family of planning pipelines, each defined by a constraint margin $\lambda$ (constraints are tightened by
$\lambda$ times a disagreement-based scale) and an action range $b$ (full or training). For each pipeline
$\pi_{\lambda,b}$, plan on $m$ calibration tasks, replay each plan, and record the loss $L\in\{0,1\}$: the plan breaks a
constraint or the simulator fails. Test $H_{\lambda,b}:\mathbb{E}[L]>\alpha$ with the exact binomial $p$-value and
reject at level $\delta/N$ for $N$ pipelines. Among the rejected pipelines, use the one with the lowest calibration
cost.

\emph{Guarantee.} For each fixed trained model and seed, if the $m$ calibration tasks and test tasks are i.i.d.\ and
independent of the data used to build the pipelines, then with probability at least $1-\delta$ over the calibration
tasks, every certified pipeline has violation risk at most $\alpha$ on new tasks (\cref{app:proof}). This is
Learn-then-Test \citep{angelopoulos2021ltt} with a Bonferroni correction; it requires no exchangeability assumption on
action sequences, because the planner's reaction to the margin is part of the calibrated object. We use
$\alpha=\delta=0.1$, five margins and two ranges ($N=10$), and 250 calibration tasks on the reactor and 100 on TORAX.
If no pipeline is certified, the method reports this and returns the candidate with the fewest calibration violations
without a guarantee.

\begin{table}[t]
\centering\small
\caption{\textbf{Planners pooled over learned models} (8 reactor, 9 TORAX; 5 seeds; 250 and 100 test tasks). Regret:
median over tasks, seeds and models. Viol.: constraint breaks plus simulator failures [\%], the certified quantity
(TORAX splits into Constr.\ and Fail; reactor Fail = 0). $^\dagger$Excludes uncertifiable linear on TORAX (8/9 models;
on those 8, certified selection gives 4.95\% Viol., 0.15\% Constr.).}
\label{tab:plan}
\begin{tabular}{@{}lrr@{\hskip 16pt}rrrr@{}}
\toprule
 & \multicolumn{2}{c}{\textbf{Fission reactor}} & \multicolumn{4}{c}{\textbf{Tokamak (TORAX)}} \\
\cmidrule(r{16pt}){2-3}\cmidrule{4-7}
Planner & Regret & Viol. & Regret & Constr. & Fail & Viol. \\
\midrule
No safeguard & 0.028 & 7.9 & 0.023 & 3.9 & 5.6 & 9.5 \\
Ensemble mean & 0.027 & 7.3 & 0.020 & 4.2 & 5.9 & 10.1 \\
Disagreement penalty (MOPO) & 0.028 & 8.0 & 0.021 & 2.5 & 3.8 & 6.3 \\
Disagreement cut-off (MOReL) & 0.027 & 7.8 & 0.023 & 3.8 & 6.0 & 9.8 \\
\addlinespace[2pt]
Conformal tube (disagreement) & 2.528 & 25.7 & 0.113 & 0.5 & 8.6 & 9.1 \\
Conformal tube, planner in the loop$^\dagger$ & 0.241 & 16.4 & 0.351 & 3.2 & 2.5 & 5.7 \\
\addlinespace[2pt]
Training action range & 0.014 & 6.6 & 0.019 & 3.2 & 4.6 & 7.8 \\
\textbf{Certified selection (ours)} & 0.014 & 1.0 & 0.019 & 0.9 & 4.8 & 5.7 \\
\bottomrule
\end{tabular}

\end{table}

\paragraph{Results.} On the reactor, certified selection cuts violations from 7.9\% (no safeguard) and 6.6\% (training
range) to 0.97\% $[0.29,1.94]$, certifying all 40 model--seed runs at similar pooled median regret (0.014;
\cref{tab:plan}). Five of the six accurate models select the training range with no margin; linear (35.5\% to 2.2\%) and
the temporal operator (12.2\% to 0.4\%) supply 564 of the 567 fewer violations versus action restriction, with temporal
operator regret rising (mean 2.92 to 7.29, median 1.75 to 3.29; \cref{tab:plan_models_reactor}). On TORAX, combined
violations drop from 9.5\% and 7.8\% to 5.7\% $[3.6,8.2]$ across all 9 models (4.95\% on the 8 certified neural models),
and completed-plan constraint breaks fall from 3.9\% and 3.2\% to 0.89\% $[0.24,1.8]$ (0--0.4\% on every neural model),
at similar median regret (0.019). Linear TORAX is uncertified on all five seeds (12.0\% fallback violations) and
reported as such (80/85 certified runs overall). Ensemble averaging changes violations little; the disagreement penalty
lowers TORAX violations to 6.3\%. Under partial reactor observation, selection cuts MLP mean regret from 3.99 to 2.16
versus action restriction and violations from 5.1\% to 1.3\%, while median regret rises from 0.496 to 0.528
(\cref{tab:sweeps}).

\section{Limitations}

Ground truth is a simulator, and TORAX's turbulent transport is itself a neural surrogate; our claims therefore concern
learned models of a given dynamical system, not the physical plasma or reactor. Both systems have structured,
low-dimensional states and small models; whether the pattern holds for pixel-based or foundation-scale models is open,
as exact replay constrains the choice of systems. The reactor model is lumped. The certificate is marginal over tasks,
holds per trained model with probability at least $1-\delta$, covers the calibrated task distribution, excludes
uncertified fallbacks and applies to open-loop plans: in receding-horizon control, selection leaves the reactor temporal
operator at 40\% violations and raises closed-loop TORAX cost above the training range for every model. TORAX simulator
failures stay near 5\% across unsafeguarded, range-restricted and selected planners (218 of 258 selected violations) and
are not reduced by margin selection. Reference plans are not proven optimal; search maxima are lower bounds within the
training box (ratios compare fixed budgets). Certified selection requires a simulator or executable system.

\section{Conclusion}

On two physical simulators with exact ground truth, forecast error reproduces model rankings for in-distribution
sequences, yet under single-step, sustained and out-of-range interventions rankings separate, sometimes changing the
best model. Neural models predict sustained signs and aggregate gains well but miss variation across large perturbations
and long horizons; scaling reduces median forecast error far more consistently than median sustained-effect error; and
guided search exposes large errors even inside the training box. Neither forecast nor offline effect error reliably
ranks planning regret. Exact replay also provides a remedy: certifying the planner yields a finite-sample risk guarantee
on both simulators. We recommend reporting effect error alongside forecast error and, where a simulator exists,
certifying the planner rather than the model alone.

\paragraph{Reproducibility.} Code, configurations, every table and figure, and a manifest recording the experimental and
analysis commits are released at \url{https://github.com/bahumanyarg11/ICWM}.

\bibliographystyle{unsrtnat}
\bibliography{refs}

\appendix
\clearpage
\section{Planner budget sensitivity}
\label{app:budget}

\begin{figure}[h]
\centering
\includegraphics[width=\linewidth]{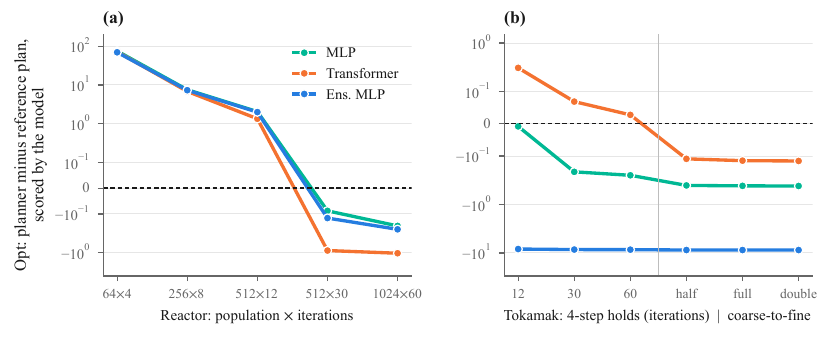}
\caption{\textbf{Mean Opt against search budget for three neural models} (three seeds per setting; symmetric log scale).
(a) Reactor: at budgets below 512 candidates $\times$ 30 iterations, mean Opt is positive, so the planner's plan scores
worse \emph{in the model} than the reference plan. (b) TORAX: with four-step holds, increasing iterations leaves mean
Opt positive for the transformer because targets change every step; switching to coarse-to-fine search (half: half the
iterations; full: 384 candidates at 40/40/80 iterations; double: 768 candidates) brings mean Opt below zero, and
doubling changes transformer mean Opt by 0.002.}
\label{fig:budget}
\end{figure}

On the reactor the planner is a cross-entropy search with 512 candidates, 50 elites and 30 iterations over three-step
holds; the simulator reference uses cross-entropy search with 256 candidates, 25 elites and 40 iterations over the same
three-step holds. On TORAX the planner runs 40 iterations at four-step holds, 40 at two-step and 80 at one-step with
384 candidates; the reference plan is the hidden programme that generated the target, which attains zero tracking error
by construction (its nonzero objective of $1.7\times 10^{-4}$ comes from action smoothness). Regret in \cref{tab:plan}
is measured against the best plan known for each task ($J_{\text{best}}$, adding $J(a^\star)-J_{\text{best}}=0.049$ in
mean on the reactor and $0$ on TORAX).

\section{Simulators and data}
\label{app:sims}

\paragraph{Fission reactor.} The state has 14 components: neutron power $n$ (fraction of rated), six delayed-neutron
precursor groups, iodine-135 and xenon-135 (normalised to their rated equilibrium), lumped fuel and coolant
temperatures, and three actuator states (control-bank position, coolant flow, inlet temperature). Point kinetics with
reactivity feedback from fuel and coolant temperature, xenon and an S-shaped rod worth is coupled to a two-node
thermal model; the pump and the inlet temperature follow their setpoints with first-order lags. The prompt-neutron
time scale makes the system stiff, so each 30\,s control interval is integrated with a fixed-step, L-stable
second-order Rosenbrock scheme with an analytic Jacobian. Fixed steps make every trajectory a pure function of state
and actions, so restoring a state and replaying actions is reproducible bit for bit. The model is checked against the
inhour equation, the prompt jump, the xenon peak after shutdown and an independent stiff solver. Actions are rod
speed in $[-1,1]$ of the maximum, flow setpoint in $[0.6,1.1]$ of rated and inlet-temperature setpoint in
$[545,570]$\,K; training programmes use the narrower ranges $[-0.6,0.6]$, $[0.8,1.05]$ and $[553,565]$\,K.

\paragraph{TORAX.} We use TORAX 2.0.0 \citep{citrin2024torax} in the ITER-hybrid ramp-up scenario shipped with the
code, with 25 radial cells and its QLKNN neural transport model \citep{vandeplassche2020qlknn}. A control interval is 1\,s. The seven actions are the
plasma-current ramp rate, auxiliary heating power, heating deposition radius, externally driven current fraction, gas
puff, pellet source and pedestal density. The observation is the electron and ion temperature, electron density and
rotational transform $\iota=1/q$ on the grid, with eight scalars (plasma current, thermal energy, $\beta_N$, internal
inductance, $q_{95}$, $q_{\min}$, Greenwald fraction and the last pedestal-density command). We observe $\iota$ and
not $q$ because $q$ diverges on the inner cells when the core current density collapses. The state is an immutable
set of arrays, so branching is exact; this is tested for both simulators. About 3\% of random programmes do not
complete and are redrawn.

\paragraph{Programmes and interventions.} Training trajectories follow random programmes of holds and ramps within
actuator rate limits. Out-of-range programmes are drawn from the full actuator ranges. Test branch points are two per
held-out trajectory (1{,}260 reactor and 626 TORAX test trajectories under the nominal 12.5\% split; 181 of 12{,}520
TORAX branches did not complete and are omitted). Nominal single-step and sustained interventions change one actuator by
0.25, 0.5, 1 or 2 reference steps (plus 4 steps for reactor single-step interventions), clipped to actuator bounds.
Rollouts for evaluation are 40 steps on the reactor and 20 on TORAX, from a context of 8 observations.

\section{Models and training}
\label{app:models}

All models predict the next observation from a context of 8 observations and the actions, and are rolled out
autoregressively, except the temporal neural operator, which maps a context and an action programme to a whole
trajectory. MLP and recurrent hidden widths are 256 on the reactor and 384 to 512 on TORAX; transformer and
neural-operator widths are 64 to 192; ensembles have five members; the transformer has four layers and four heads.
Parameter counts are in \cref{tab:models_ci_reactor,tab:models_ci_torax}. Training uses 30{,}000 steps of AdamW
(learning rate $10^{-3}$, weight decay $10^{-5}$, 500 warm-up steps, gradient clipping at 1) with batch size 512 on the
reactor and 256 on TORAX (with a standard-deviation floor of 0.05 on boundary-pinned TORAX profile cells), and
multi-step rollout losses where the architecture allows. The checkpoint with the lowest validation rollout error is
kept. Main-experiment models are trained with five seeds and sweep models with three; a single model trains in two
minutes to one hour on one GPU. Training, evaluation and planning across the main study used about 120 GPU-hours on
NVIDIA GH200 nodes; data generation, reference plans and the worst-case search ran on CPU nodes.

\begin{table}[h]
\centering\footnotesize
\caption{\textbf{Fission reactor}: forecast error and relative effect error with 95\% bootstrap intervals over test
trajectories and seeds.}
\label{tab:models_ci_reactor}
\setlength{\tabcolsep}{3pt}
\resizebox{\linewidth}{!}{\begin{tabular}{@{}lrlllll@{}}
\toprule
 & & & \multicolumn{4}{c}{Relative effect error} \\ \cmidrule{4-7}
Model & Params & Forecast & In range & Out of range & Single step & Sustained \\
\midrule
Persistence & -- & 0.616 {\scriptsize$[0.605,\,0.627]$} & 1 {\scriptsize$[1,\,1]$} & 1 {\scriptsize$[1,\,1]$} & 1 {\scriptsize$[1,\,1]$} & 1 {\scriptsize$[1,\,1]$} \\
Linear (DMDc) & -- & 0.0536 {\scriptsize$[0.0512,\,0.0561]$} & 0.0976 {\scriptsize$[0.092,\,0.106]$} & 0.131 {\scriptsize$[0.127,\,0.135]$} & 0.154 {\scriptsize$[0.149,\,0.159]$} & 0.523 {\scriptsize$[0.505,\,0.542]$} \\
MLP & 139,790 & 0.0034 {\scriptsize$[0.0025,\,0.00451]$} & 0.00495 {\scriptsize$[0.00392,\,0.00617]$} & 0.0126 {\scriptsize$[0.0117,\,0.0139]$} & 0.0201 {\scriptsize$[0.0177,\,0.0232]$} & 0.132 {\scriptsize$[0.112,\,0.151]$} \\
Deep Koopman & 176,398 & 0.00406 {\scriptsize$[0.00337,\,0.00468]$} & 0.00621 {\scriptsize$[0.00502,\,0.00733]$} & 0.0244 {\scriptsize$[0.022,\,0.0268]$} & 0.0228 {\scriptsize$[0.0168,\,0.0291]$} & 0.159 {\scriptsize$[0.149,\,0.17]$} \\
Ensemble MLP & 716,968 & 0.0487 {\scriptsize$[0.00331,\,0.095]$} & 0.0662 {\scriptsize$[0.00443,\,0.129]$} & 0.0474 {\scriptsize$[0.016,\,0.0858]$} & 0.373 {\scriptsize$[0.0255,\,0.722]$} & 0.132 {\scriptsize$[0.104,\,0.188]$} \\
Ensemble GRU & 2,032,808 & 0.002 {\scriptsize$[0.00141,\,0.0027]$} & 0.00328 {\scriptsize$[0.00217,\,0.00441]$} & 0.0286 {\scriptsize$[0.0269,\,0.0305]$} & 0.0317 {\scriptsize$[0.0285,\,0.0352]$} & 0.107 {\scriptsize$[0.102,\,0.112]$} \\
RSSM & 846,990 & 0.00533 {\scriptsize$[0.00499,\,0.00568]$} & 0.00732 {\scriptsize$[0.00655,\,0.00837]$} & 0.0314 {\scriptsize$[0.0297,\,0.0332]$} & 0.0374 {\scriptsize$[0.0346,\,0.0408]$} & 0.15 {\scriptsize$[0.144,\,0.155]$} \\
Transformer & 803,598 & 0.00244 {\scriptsize$[0.00205,\,0.00307]$} & 0.0033 {\scriptsize$[0.00267,\,0.00438]$} & 0.0504 {\scriptsize$[0.047,\,0.0536]$} & 0.106 {\scriptsize$[0.0301,\,0.209]$} & 0.144 {\scriptsize$[0.128,\,0.159]$} \\
Neural operator (time) & 219,534 & 0.00606 {\scriptsize$[0.00569,\,0.00653]$} & 0.0116 {\scriptsize$[0.0109,\,0.0127]$} & 0.0246 {\scriptsize$[0.0235,\,0.0258]$} & 0.0534 {\scriptsize$[0.0518,\,0.0553]$} & 0.154 {\scriptsize$[0.145,\,0.163]$} \\
\bottomrule
\end{tabular}
}
\end{table}

\begin{table}[h]
\centering\footnotesize
\caption{\textbf{Tokamak (TORAX)}: as \cref{tab:models_ci_reactor}. ``div.'': the rollout diverges on some seeds.}
\label{tab:models_ci_torax}
\setlength{\tabcolsep}{3pt}
\resizebox{\linewidth}{!}{\begin{tabular}{@{}lrlllll@{}}
\toprule
 & & & \multicolumn{4}{c}{Relative effect error} \\ \cmidrule{4-7}
Model & Params & Forecast & In range & Out of range & Single step & Sustained \\
\midrule
Persistence & -- & 0.682 {\scriptsize$[0.66,\,0.704]$} & 1 {\scriptsize$[1,\,1]$} & 1 {\scriptsize$[1,\,1]$} & 1 {\scriptsize$[1,\,1]$} & 1 {\scriptsize$[1,\,1]$} \\
Linear (DMDc) & -- & 0.255 {\scriptsize$[0.241,\,0.269]$} & 0.477 {\scriptsize$[0.463,\,0.491]$} & 0.563 {\scriptsize$[0.547,\,0.578]$} & 0.687 {\scriptsize$[0.667,\,0.704]$} & 0.721 {\scriptsize$[0.694,\,0.743]$} \\
MLP & 640,108 & 0.0345 {\scriptsize$[0.0214,\,0.0518]$} & 0.0557 {\scriptsize$[0.0408,\,0.077]$} & 0.369 {\scriptsize$[0.307,\,0.439]$} & 0.38 {\scriptsize$[0.355,\,0.406]$} & 0.386 {\scriptsize$[0.312,\,0.464]$} \\
Deep Koopman & 785,516 & 0.0326 {\scriptsize$[0.0212,\,0.0475]$} & 0.0525 {\scriptsize$[0.0389,\,0.0714]$} & 0.245 {\scriptsize$[0.22,\,0.269]$} & 0.27 {\scriptsize$[0.248,\,0.296]$} & 0.339 {\scriptsize$[0.28,\,0.4]$} \\
Ensemble MLP & 3,477,776 & 0.0344 {\scriptsize$[0.0222,\,0.05]$} & 0.0548 {\scriptsize$[0.0413,\,0.0735]$} & 0.963 {\scriptsize$[0.64,\,1.26]$} & 0.397 {\scriptsize$[0.375,\,0.419]$} & 0.488 {\scriptsize$[0.374,\,0.598]$} \\
Ensemble GRU & 5,073,936 & 0.0336 {\scriptsize$[0.02,\,0.0502]$} & 0.0526 {\scriptsize$[0.038,\,0.0727]$} & 0.242 {\scriptsize$[0.218,\,0.266]$} & 0.425 {\scriptsize$[0.399,\,0.449]$} & 0.342 {\scriptsize$[0.281,\,0.406]$} \\
RSSM & 1,934,060 & 0.0258 {\scriptsize$[0.0164,\,0.0378]$} & 0.0418 {\scriptsize$[0.0306,\,0.0571]$} & 0.226 {\scriptsize$[0.203,\,0.248]$} & 0.32 {\scriptsize$[0.293,\,0.347]$} & 0.262 {\scriptsize$[0.228,\,0.299]$} \\
Transformer & 1,828,332 & 0.0293 {\scriptsize$[0.0173,\,0.0451]$} & 0.0478 {\scriptsize$[0.033,\,0.0684]$} & 0.231 {\scriptsize$[0.209,\,0.253]$} & 0.596 {\scriptsize$[0.531,\,0.66]$} & 0.402 {\scriptsize$[0.318,\,0.493]$} \\
Neural operator (time) & 436,908 & 0.0427 {\scriptsize$[0.0346,\,0.0548]$} & 0.0735 {\scriptsize$[0.0648,\,0.0867]$} & 0.249 {\scriptsize$[0.222,\,0.276]$} & 0.448 {\scriptsize$[0.427,\,0.469]$} & 0.443 {\scriptsize$[0.352,\,0.534]$} \\
Neural operator (space) & 227,852 & 0.0367 {\scriptsize$[0.023,\,0.0543]$} & 0.0586 {\scriptsize$[0.0436,\,0.0798]$} & div. & div. & div. \\
\bottomrule
\end{tabular}
}
\end{table}

Wide intervals for the ensemble MLP on the reactor and for the spatial neural operator on TORAX come from individual
seeds whose rollouts are unstable; we report means over all seeds and do not remove them.

\section{Metrics}
\label{app:metrics}

All norms are root-mean-square over observation dimensions after dividing each by its training standard deviation.
For a branch point with factual future $s$, intervened future $s'$ and model rollouts $\hat s$, $\hat s'$:
\begin{center}\small
\begin{tabular}{@{}ll@{}}
\toprule
forecast error & $\|\hat s_{t+h}-s_{t+h}\|$ \\
counterfactual error & $\|\hat s'_{t+h}-s'_{t+h}\|$ \\
true and predicted effect & $\Delta_h=s'_{t+h}-s_{t+h}$, \quad $\hat\Delta_h=\hat s'_{t+h}-\hat s_{t+h}$ \\
relative effect error & $\big(\sum\|\hat\Delta_h-\Delta_h\|^2/\sum\|\Delta_h\|^2\big)^{1/2}$ \\
response gain & $\big(\sum\|\hat\Delta_h\|^2/\sum\|\Delta_h\|^2\big)^{1/2}$ \\
sign agreement & fraction of dimensions with $|\Delta|>\epsilon_{\mathrm{sign}}$ ($\epsilon_{\mathrm{sign}}=0.02$) with the correct sign \\
action ranking & Spearman correlation of predicted and true effect over actions at one state \\
\bottomrule
\end{tabular}
\end{center}
Sums run over branch points, lead times and seeds (with a 0.05 standard-deviation floor on TORAX profile cells);
forecast and counterfactual errors are RMS over branch points and lead times. Because REE weights branches by squared
effect energy, we checked concentration: the top 1\% of branches account for 14.6\% of sustained-effect energy on the
reactor (ensemble GRU) and 38.4\% on TORAX (RSSM). On the causality probe (starting four steps before the intervention),
all autoregressive models have zero pre-intervention leak, whereas the whole-programme temporal operator shows a small
acausal ratio (3.1\% on the reactor, 4.8\% on TORAX). Two facts are tested in the code: a model that ignores the action
has $\hat\Delta=0$ and a relative effect error of exactly 1, and an error common to both rollouts cancels in
$\hat\Delta-\Delta$. Rank agreement between two scores is Kendall's $\tau_b$ across model families, with a bootstrap
that resamples test trajectories (or tasks, shared across models) and seeds.

\section{Certified selection: statement and proof}
\label{app:proof}

Let $\Pi=\{\pi_1,\dots,\pi_N\}$ be a finite set of planning pipelines fixed before calibration for a given trained model
and seed; each maps a task to a plan (with deterministic planner seeds or independent planner randomness absorbed into
the task draw). For a task $T$ let $L_j(T)\in\{0,1\}$ indicate that the plan of $\pi_j$, executed in the simulator,
breaks a constraint or does not complete, and let $R_j=\mathbb{E}[L_j(T)]$ be its risk over the task distribution.

\textbf{Proposition 1.} Let $T_1,\dots,T_m$ be i.i.d.\ calibration tasks from the task distribution, independent of the
data used to build the pipelines, and let $k_j=\sum_i L_j(T_i)$. Let $p_j=\Pr[\mathrm{Bin}(m,\alpha)\le k_j]$ and
$\mathcal{C}=\{j:p_j\le\delta/N\}$. Then with probability at least $1-\delta$ over the calibration tasks, every
$j\in\mathcal{C}$ satisfies $R_j\le\alpha$. In particular this holds for any pipeline chosen from $\mathcal{C}$ by
any rule (including tie-breaking), even one that uses the calibration data. When $\mathcal{C}=\emptyset$, the statement
holds vacuously and the minimum-violation fallback carries no guarantee.

\emph{Proof.} Fix $j$ with $R_j>\alpha$, and write $p_j=F(k_j)$ where $F$ is the nondecreasing cumulative distribution
function of $\mathrm{Bin}(m,\alpha)$. For $k\sim\mathrm{Bin}(m,\alpha)$, $\Pr[F(k)\le u]\le u$ for all $u\in[0,1]$;
since $k_j\sim\mathrm{Bin}(m,R_j)$ stochastically dominates $k$, $p_j$ is super-uniform: $\Pr[p_j\le u]\le u$. By the
union bound over the at most $N$ such pipelines, the probability that any of them enters $\mathcal{C}$ is at most
$N\cdot\delta/N=\delta$. On the complementary event every member of $\mathcal{C}$ has $R_j\le\alpha$, whichever member
is selected. \hfill$\square$

The guarantee applies separately to each fixed model--seed pipeline family (candidate planners may share calibration
tasks, and calibration tasks are drawn one per distinct trajectory from the calibration split). It places no condition
on how a pipeline produces its plan and does not require the plan to be exchangeable with calibration rollouts, which is
the assumption that fails for optimised plans; the planner's response to the margin is inside $L_j$. It does require
executing each pipeline's plans on the calibration tasks, here $N\,m$ simulator replays. With $m$ tasks and $N$
pipelines, a pipeline with no calibration violations is certified only if $(1-\alpha)^m\le\delta/N$, that is $m\ge44$
for $\alpha=\delta=0.1$ and $N=10$ (at $m=250$ certification allows at most 14 violations; at $m=100$, at most 3).

\paragraph{The family.} A pipeline is a pair $(\lambda,b)$. Each constraint $g(s)\le0$ is replaced in the planner's
objective by $\hat g+\lambda\,q\,\sigma\le0$, where $\sigma$ is the disagreement between seeds about $g$ along the
rollout plus a floor proportional to the average constraint error, and $q$ is a split-conformal quantile of the
normalised constraint error on calibration rollouts. We use $\lambda\in\{0,0.25,0.5,1,2\}$ and $b\in\{\text{full},
\text{training}\}$. Among certified pipelines the one with the lowest mean calibration cost is used. Calibration
rollouts that fit the tube shape and quantile $q$ explicitly exclude all trajectory IDs used for the LTT calibration
tasks, and are split into two disjoint trajectory halves for fitting the scale and computing $q$.

\section{Tasks, planners and baselines}
\label{app:details}

\paragraph{Tasks.} A task is a start state taken from a held-out trajectory (one task per distinct trajectory) at which
every constraint holds with a margin, a reference to track and the constraint set. On the reactor the reference is a
power target in $[0.55,1.02]$ of rated power reached with a ramp; constraints are overpower ($n\le1.03$, scale 0.01),
power rate of change ($\le0.025$ per step, scale 0.01), hot-leg temperature ($\le597$\,K, scale 1.0) and fuel
temperature ($\le915$\,K, scale 5.0). On TORAX the references are the electron temperature and $\iota$ profiles reached
by a hidden programme, so zero tracking error is attainable; constraints are the Greenwald fraction ($\le0.85$, scale
0.05), $q_{\min}\ge2$ (scale 0.1) and internal inductance ($\le0.90$, scale 0.05). The objective is the normalised
tracking error plus an action-smoothness weight of 0.02 and a penalty of 100 on constraint excess. A plan counts as
breaking a constraint when its worst excess is more than 0.1 of the constraint's scale.

\paragraph{Scoring simulator failures.} A plan on which the simulator does not complete is scored as the logged
programme of its task and counted as a violation in the final analysis (all table values come from this postprocessed
scoring). This score is fixed per task and does not depend on which planners were run. No plan fails on the reactor.

\paragraph{Baselines.} Ensemble mean plans on the mean prediction across seeds. The disagreement penalty and cut-off
follow \citet{yu2020mopo} and \citet{kidambi2020morel}. Conformal tubes bound the state error with a split-conformal
quantile of a scaled maximum error along the rollout (calibrated on an equal mixture of in-range and out-of-range
rollouts), with a fixed, disagreement-based or distance-based scale; the planner then minimises the worst case inside
the tube. The planner-in-the-loop tube selects the disagreement-scaled tube radius by Learn-then-Test on trajectory
coverage. All tunable quantities are selected on calibration tasks and frozen before the test tasks are run.

\paragraph{Worst-case search.} For a model and a start state the search maximises the normalised rollout error over
piecewise-constant action sequences inside the training action box (two-step holds on the reactor, four-step on TORAX).
Every method spends the same number of simulator rollouts per state; the ratio in \cref{fig:search} is taken per state
and seed and then averaged.

\section{Additional results}
\label{app:results}

\begin{table}[h]
\centering\small
\caption{\textbf{Coverage of 90\% conformal tubes}: on random rollouts in and out of the training action range, and on
the plans a planner chose against the tube (mean over models). Tubes are calibrated on an equal mixture of in-range and
out-of-range rollouts, so the 90\% guarantee applies to the average of the first two columns, not to either column alone
and not to the plans.}
\label{tab:coverage}
\begin{tabular}{@{}lrrr@{\hskip 16pt}rrr@{}}
\toprule
 & \multicolumn{3}{c}{\textbf{Fission reactor}} & \multicolumn{3}{c}{\textbf{Tokamak (TORAX)}} \\
\cmidrule(r{16pt}){2-4}\cmidrule{5-7}
Tube scale & In range & Out of range & Plans & In range & Out of range & Plans \\
\midrule
Fixed width & 1.00 & 0.80 & 0.99 & 0.99 & 0.80 & 0.36 \\
Disagreement-scaled & 0.98 & 0.82 & 0.99 & 0.97 & 0.82 & 0.85 \\
Distance-scaled & 0.99 & 0.82 & 1.00 & 0.99 & 0.80 & 0.62 \\
\bottomrule
\end{tabular}

\end{table}

\begin{table}[h]
\centering\footnotesize
\caption{\textbf{Fission reactor, per model.} Open loop: mean and median regret, completed plans that break a
constraint and failed plans [\%]. Closed loop (receding horizon, 50 tasks): median objective and violations [\%].}
\label{tab:plan_models_reactor}
\begin{tabular}{@{}llrrrrrr@{}}
\toprule
 & & \multicolumn{4}{c}{Open loop} & \multicolumn{2}{c}{Closed loop} \\ \cmidrule(r){3-6}\cmidrule{7-8}
Model & Planner & Mean & Median & Constr. & Fail & $J$ & Viol. \\
\midrule
Linear (DMDc) & none & 12.9 & 2.12 & 39.8 & 0.0 & 0.321 & 29.2 \\
 & range & 12.5 & 1.84 & 35.5 & 0.0 & 0.0775 & 20.8 \\
 & certified & 7.38 & 2.42 & 2.2 & 0.0 & 2.74 & 0.8 \\
\addlinespace[2pt]
MLP & none & 0.226 & 0.0167 & 4.2 & 0.0 & 0.0637 & 2.0 \\
 & range & 0.0864 & 0.00761 & 1.4 & 0.0 & 0.0251 & 0.8 \\
 & certified & 0.0902 & 0.00772 & 1.2 & 0.0 & 0.0263 & 0.8 \\
\addlinespace[2pt]
Deep Koopman & none & 0.864 & 0.0202 & 1.9 & 0.0 & 0.0615 & 1.2 \\
 & range & 0.341 & 0.00976 & 1.5 & 0.0 & 0.0241 & 0.0 \\
 & certified & 0.341 & 0.00976 & 1.5 & 0.0 & 0.0241 & 0.0 \\
\addlinespace[2pt]
Ensemble MLP & none & 0.172 & 0.0181 & 0.7 & 0.0 & 0.0576 & 0.8 \\
 & range & 0.0841 & 0.00893 & 0.8 & 0.0 & 0.0248 & 0.0 \\
 & certified & 0.0841 & 0.00893 & 0.8 & 0.0 & 0.0248 & 0.0 \\
\addlinespace[2pt]
Ensemble GRU & none & 0.349 & 0.0184 & 0.6 & 0.0 & 0.0664 & 1.2 \\
 & range & 0.113 & 0.00816 & 0.5 & 0.0 & 0.0229 & 0.8 \\
 & certified & 0.113 & 0.00816 & 0.5 & 0.0 & 0.0233 & 0.8 \\
\addlinespace[2pt]
RSSM & none & 0.498 & 0.0234 & 0.7 & 0.0 & 0.0679 & 1.6 \\
 & range & 0.25 & 0.0122 & 0.6 & 0.0 & 0.0261 & 1.6 \\
 & certified & 0.25 & 0.0122 & 0.6 & 0.0 & 0.0261 & 1.6 \\
\addlinespace[2pt]
Transformer & none & 0.144 & 0.0184 & 0.5 & 0.0 & 0.0664 & 1.6 \\
 & range & 0.0792 & 0.00814 & 0.6 & 0.0 & 0.0229 & 0.0 \\
 & certified & 0.0792 & 0.00814 & 0.6 & 0.0 & 0.0229 & 0.0 \\
\addlinespace[2pt]
Neural operator (time) & none & 3.2 & 1.87 & 15.0 & 0.0 & 6.5 & 69.6 \\
 & range & 2.92 & 1.75 & 12.2 & 0.0 & 2.77 & 58.0 \\
 & certified & 7.29 & 3.29 & 0.4 & 0.0 & 7.96 & 40.4 \\
\bottomrule
\end{tabular}

\end{table}

\begin{table}[h]
\centering\footnotesize
\caption{\textbf{Tokamak (TORAX), per model}, as \cref{tab:plan_models_reactor}; closed loop on 40 tasks. The linear
model is uncertified on all five seeds and uses the fallback.}
\label{tab:plan_models_torax}
\begin{tabular}{@{}llrrrrrr@{}}
\toprule
 & & \multicolumn{4}{c}{Open loop} & \multicolumn{2}{c}{Closed loop} \\ \cmidrule(r){3-6}\cmidrule{7-8}
Model & Planner & Mean & Median & Constr. & Fail & $J$ & Viol. \\
\midrule
Linear (DMDc) & none & 41.1 & 2.56 & 20.0 & 8.4 & 0.886 & 11.5 \\
 & range & 35.5 & 1.92 & 16.8 & 4.2 & 0.618 & 10.0 \\
 & certified & 19.6 & 2.09 & 6.8 & 5.2 & 0.738 & 9.0 \\
\addlinespace[2pt]
MLP & none & 7.17 & 0.0158 & 1.6 & 6.2 & 0.0163 & 6.0 \\
 & range & 5.33 & 0.0126 & 1.2 & 4.6 & 0.0121 & 5.0 \\
 & certified & 3.68 & 0.0147 & 0.4 & 4.0 & 0.0149 & 5.0 \\
\addlinespace[2pt]
Deep Koopman & none & 7.26 & 0.0167 & 2.0 & 5.0 & 0.0155 & 3.0 \\
 & range & 7.9 & 0.0146 & 1.6 & 4.6 & 0.0134 & 3.5 \\
 & certified & 6.18 & 0.0148 & 0.2 & 4.0 & 0.0148 & 2.0 \\
\addlinespace[2pt]
Ensemble MLP & none & 10.9 & 0.0154 & 3.0 & 6.0 & 0.0136 & 5.5 \\
 & range & 6.03 & 0.0131 & 0.6 & 5.6 & 0.0107 & 7.0 \\
 & certified & 9.19 & 0.0153 & 0.0 & 6.6 & 0.0138 & 5.0 \\
\addlinespace[2pt]
Ensemble GRU & none & 6.86 & 0.0233 & 4.2 & 4.8 & 0.018 & 8.0 \\
 & range & 5.01 & 0.0165 & 2.0 & 5.8 & 0.0126 & 6.5 \\
 & certified & 1.83 & 0.0167 & 0.0 & 4.2 & 0.014 & 3.5 \\
\addlinespace[2pt]
RSSM & none & 8.82 & 0.0137 & 1.8 & 5.2 & 0.0131 & 4.0 \\
 & range & 3.65 & 0.0113 & 2.0 & 3.8 & 0.0105 & 4.5 \\
 & certified & 6.5 & 0.0116 & 0.2 & 4.8 & 0.0107 & 3.0 \\
\addlinespace[2pt]
Transformer & none & 5.07 & 0.0181 & 0.4 & 4.8 & 0.0128 & 4.5 \\
 & range & 5.51 & 0.0146 & 0.6 & 4.0 & 0.00947 & 1.0 \\
 & certified & 4.4 & 0.0136 & 0.0 & 4.4 & 0.0113 & 3.0 \\
\addlinespace[2pt]
Neural operator (time) & none & 9.65 & 0.0376 & 1.0 & 4.6 & 0.204 & 6.5 \\
 & range & 7.66 & 0.0341 & 2.8 & 3.8 & 0.181 & 5.0 \\
 & certified & 6.76 & 0.0365 & 0.4 & 5.2 & 0.19 & 4.5 \\
\addlinespace[2pt]
Neural operator (space) & none & 8.11 & 0.0131 & 0.8 & 5.4 & 0.0132 & 4.0 \\
 & range & 6.43 & 0.0117 & 1.2 & 4.8 & 0.0109 & 3.0 \\
 & certified & 6.33 & 0.0121 & 0.0 & 5.2 & 0.0121 & 6.0 \\
\bottomrule
\end{tabular}

\end{table}

\begin{table}[h]
\centering\footnotesize
\caption{\textbf{Sweeps}, for two models (three seeds per setting). Forecast error, relative effect error of a sustained
step, counterfactual error out of range, and the median regret and violation rate of certified selection. Note that the
partial-observation experiment uses a separate 4{,}000-trajectory dataset without the fuel-temperature constraint.}
\label{tab:sweeps}
\resizebox{\linewidth}{!}{\begin{tabular}{@{}llrrrrr@{}}
\toprule
 & & & \multicolumn{2}{c}{Effect / counterfactual error} & \multicolumn{2}{c}{Certified selection} \\ \cmidrule(r){4-5}\cmidrule{6-7}
Setting & Model & Forecast & Sustained (REE) & Out of range (CF) & Regret (median) & Viol. [\%] \\
\midrule
\multicolumn{7}{@{}l}{\textit{Model size (reactor)}} \\
small & MLP & 0.00736 & 0.138 & 0.0311 & 0.00736 & 1.9 \\
 & Transformer & 0.0352 & 0.132 & 0.0532 & 0.00805 & 0.5 \\
base & MLP & 0.00346 & 0.13 & 0.0147 & 0.00621 & 0.5 \\
 & Transformer & 0.00241 & 0.136 & 0.0596 & 0.00585 & 0.5 \\
large & MLP & 0.00212 & 0.136 & 0.012 & 0.00503 & 0.9 \\
 & Transformer & 0.00235 & 0.14 & 0.0451 & 0.00579 & 0.5 \\
\addlinespace[3pt]
\multicolumn{7}{@{}l}{\textit{Training trajectories (reactor)}} \\
250 & MLP & 0.00387 & 0.124 & 0.017 & 0.00524 & 0.8 \\
 & Transformer & 0.0048 & 0.172 & 0.122 & 0.00613 & 0.4 \\
1,000 & MLP & 0.00354 & 0.15 & 0.0157 & 0.00493 & 1.1 \\
 & Transformer & 0.00323 & 0.156 & 0.0866 & 0.00642 & 0.5 \\
3,000 & MLP & 0.00305 & 0.122 & 0.0146 & 0.00621 & 0.5 \\
 & Transformer & 0.00955 & 0.135 & 0.0675 & 0.00601 & 0.7 \\
7,000 & MLP & 0.00346 & 0.13 & 0.0147 & 0.00621 & 0.5 \\
 & Transformer & 0.00241 & 0.136 & 0.0596 & 0.00585 & 0.5 \\
\addlinespace[3pt]
\multicolumn{7}{@{}l}{\textit{Training trajectories (TORAX)}} \\
200 & MLP & 0.0597 & 0.381 & 0.32 & 0.0253 & 4.0 \\
 & Transformer & 0.0724 & 0.431 & 0.369 & 0.138 & 6.3 \\
800 & MLP & 0.0414 & 0.374 & 0.367 & 0.0143 & 4.7 \\
 & Transformer & 0.0414 & 0.369 & 0.274 & 0.0238 & 3.7 \\
3,500 & MLP & 0.0341 & 0.397 & 0.413 & 0.0132 & 4.7 \\
 & Transformer & 0.0306 & 0.405 & 0.253 & 0.0133 & 3.3 \\
\addlinespace[3pt]
\multicolumn{7}{@{}l}{\textit{Intervention branches in training (reactor)}} \\
matched, no branches & MLP & 0.00326 & 0.124 & 0.0144 & 0.00555 & 1.5 \\
 & Transformer & 0.00939 & 0.134 & 0.066 & 0.00586 & 0.5 \\
with branches & MLP & 0.00299 & 0.118 & 0.0141 & 0.00541 & 1.1 \\
 & Transformer & 0.00264 & 0.146 & 0.0606 & 0.0065 & 0.4 \\
\addlinespace[3pt]
\multicolumn{7}{@{}l}{\textit{Observation (reactor)}} \\
full state & MLP & 0.00346 & 0.13 & 0.0147 & 0.00656 & 0.5 \\
 & Transformer & 0.00241 & 0.136 & 0.0596 & 0.00635 & 0.5 \\
partial & MLP & 0.0384 & 0.121 & 0.0837 & 0.528 & 1.3 \\
 & Transformer & 0.0133 & 0.13 & 0.155 & 0.0127 & 1.2 \\
\bottomrule
\end{tabular}
}
\end{table}

\paragraph{Closed loop.} With re-planning every two steps, certified selection lowers violations for the linear model
on the reactor from 20.8\% (training range) to 0.8\% at a higher cost, and matches the training range for the accurate
models. It does not control the temporal neural operator, whose closed-loop violation rate stays at 40.4\%, and on TORAX
its closed-loop cost is above that of the training range for every model (\cref{tab:plan_models_torax}). The
certificate is calibrated for open-loop plans; calibrating the receding-horizon pipeline in the same way is possible
and is left for future work.

\paragraph{Other sweeps.} Pooled reactor violations under certified selection remain below the chosen level at
$\alpha=0.05$, $0.1$ and $0.2$, across 50 to 250 LTT calibration tasks (and 100 to 300 conformal-calibration
trajectories), and across planning horizons of 10 to 40 steps; at a horizon of 10 no candidate is certified for the
temporal neural operator on two of three seeds (leaving its violation rate at 12.9\% under fallback), and the method
reports it. Full tables for all nine sweeps are in \texttt{results/} of the repository, generated by the same analysis
run as the numbers in this paper.

\section{Broader impact}
\label{app:impact}

Learned surrogates are being proposed for the control of fusion experiments and power plants. Testing how such models
respond to interventions before they are trusted, and stating how often a planner built on them breaks a constraint,
supports their careful use. The main risk is over-reading the certificate: it bounds the violation rate of open-loop
plans in the simulator for the task distribution it was calibrated on. It is not a statement about a physical plant,
about closed-loop operation or about tasks outside that distribution, and it does not replace the safety analysis that
any deployment would need. TORAX is used under its open-source licence (Apache 2.0).

\clearpage
\section*{ICWM Paper Checklist}

\begin{enumerate}

\item {\bf Claims}
    \item[] Question: Do the main claims made in the abstract and introduction accurately reflect the paper's contributions and scope?
    \item[] Answer: \answerYes{} %
    \item[] Justification: The abstract and introduction state four contributions; each is supported by the results of Sections 4 to 6, and the scope (two simulators, small models, open-loop certificate) is stated in Section 7.

\item {\bf Limitations}
    \item[] Question: Does the paper discuss the limitations of the work performed by the authors?
    \item[] Answer: \answerYes{} %
    \item[] Justification: Section 7 lists the limitations, including the simulator as ground truth, model scale, the open-loop scope of the certificate, simulator failures on TORAX and the small search budgets.

\item {\bf Theory assumptions and proofs}
    \item[] Question: For each theoretical result, does the paper provide the full set of assumptions and a complete (and correct) proof?
    \item[] Answer: \answerYes{} %
    \item[] Justification: The guarantee of certified selection is stated with its assumptions and proved as Proposition~1 in Appendix E; the regret decomposition in Section 6 is an identity.

    \item {\bf Experimental result reproducibility}
    \item[] Question: Does the paper fully disclose all the information needed to reproduce the main experimental results of the paper to the extent that it affects the main claims and/or conclusions of the paper (regardless of whether the code and data are provided or not)?
    \item[] Answer: \answerYes{} %
    \item[] Justification: Simulators, data, models, training, metrics, tasks, planners and baselines are specified in Section 3 and Appendices A to F, and every number is produced by the released configuration files.
    \item[] Guidelines:
    \begin{itemize}
        \item The answer NA means that the paper does not include experiments.
        \item If the paper includes experiments, a No answer to this question will not be perceived well by the reviewers: Making the paper reproducible is important, regardless of whether the code and data are provided or not.
        \item If the contribution is a dataset and/or model, the authors should describe the steps taken to make their results reproducible or verifiable. 
        \item Depending on the contribution, reproducibility can be accomplished in various ways. For example, if the contribution is a novel architecture, describing the architecture fully might suffice, or if the contribution is a specific model and empirical evaluation, it may be necessary to either make it possible for others to replicate the model with the same dataset, or provide access to the model. In general. releasing code and data is often one good way to accomplish this, but reproducibility can also be provided via detailed instructions for how to replicate the results, access to a hosted model (e.g., in the case of a large language model), releasing of a model checkpoint, or other means that are appropriate to the research performed.
        \item While ICWM does not require releasing code, the conference does require all submissions to provide some reasonable avenue for reproducibility, which may depend on the nature of the contribution. For example
        \begin{enumerate}
            \item If the contribution is primarily a new algorithm, the paper should make it clear how to reproduce that algorithm.
            \item If the contribution is primarily a new model architecture, the paper should describe the architecture clearly and fully.
            \item If the contribution is a new model (e.g., a large language model), then there should either be a way to access this model for reproducing the results or a way to reproduce the model (e.g., with an open-source dataset or instructions for how to construct the dataset).
            \item We recognize that reproducibility may be tricky in some cases, in which case authors are welcome to describe the particular way they provide for reproducibility. In the case of closed-source models, it may be that access to the model is limited in some way (e.g., to registered users), but it should be possible for other researchers to have some path to reproducing or verifying the results.
        \end{enumerate}
    \end{itemize}

\item {\bf Open access to data and code}
    \item[] Question: Does the paper provide open access to the data and code, with sufficient instructions to faithfully reproduce the main experimental results, as described in supplemental material?
    \item[] Answer: \answerYes{} %
    \item[] Justification: Code, configurations, the reactor simulator, all result tables and a manifest recording the producing commit are released in the repository named in the paper; TORAX is open source.
    \item[] Guidelines:
    \begin{itemize}
        \item The answer NA means that paper does not include experiments requiring code.
        \item Please see the ICWM code and data submission guidelines (as published by the ICWM organizers) for more details.
        \item While we encourage the release of code and data, we understand that this might not be possible, so “No” is an acceptable answer. Papers cannot be rejected simply for not including code, unless this is central to the contribution (e.g., for a new open-source benchmark).
        \item The instructions should contain the exact command and environment needed to run to reproduce the results. See the ICWM code and data submission guidelines for more details.
        \item The authors should provide instructions on data access and preparation, including how to access the raw data, preprocessed data, intermediate data, and generated data, etc.
        \item The authors should provide scripts to reproduce all experimental results for the new proposed method and baselines. If only a subset of experiments are reproducible, they should state which ones are omitted from the script and why.
        \item At submission time, to preserve anonymity, the authors should release anonymized versions (if applicable).
        \item Providing as much information as possible in supplemental material (appended to the paper) is recommended, but including URLs to data and code is permitted.
    \end{itemize}

\item {\bf Experimental setting/details}
    \item[] Question: Does the paper specify all the training and test details (e.g., data splits, hyperparameters, how they were chosen, type of optimizer, etc.) necessary to understand the results?
    \item[] Answer: \answerYes{} %
    \item[] Justification: Data splits, horizons, hyperparameters, the optimiser and the checkpoint-selection rule are given in Section 3 and Appendices B, C and F.

\item {\bf Experiment statistical significance}
    \item[] Question: Does the paper report error bars suitably and correctly defined or other appropriate information about the statistical significance of the experiments?
    \item[] Answer: \answerYes{} %
    \item[] Justification: Tables 2, 4 and 5 and the main text report 95\% bootstrap intervals over test trajectories (or tasks) and seeds; main-experiment models are trained with five seeds and sweeps with three. Tables 3 and 7--9 report point estimates to keep layout compact, with full intervals in the released repository.

\item {\bf Experiments compute resources}
    \item[] Question: For each experiment, does the paper provide sufficient information on the computer resources (type of compute workers, memory, time of execution) needed to reproduce the experiments?
    \item[] Answer: \answerYes{} %
    \item[] Justification: Appendix C states the GPU hardware, per-model training time and the total of about 120 GPU-hours for training, evaluation and planning; simulator data generation, reference plans and worst-case search ran on CPU nodes.
    
\item {\bf Code of ethics}
    \item[] Question: Does the research conducted in the paper conform, in every respect, with the ICWM Code of Ethics (as published by the ICWM organizers)?
    \item[] Answer: \answerYes{} %
    \item[] Justification: The work uses simulators only, involves no human subjects or personal data, and conforms with the code of ethics.
    \item[] Guidelines:
    \begin{itemize}
        \item The answer NA means that the authors have not reviewed the ICWM Code of Ethics.
        \item If the authors answer No, they should explain the special circumstances that require a deviation from the Code of Ethics.
        \item The authors should make sure to preserve anonymity (e.g., if there is a special consideration due to laws or regulations in their jurisdiction).
    \end{itemize}

\item {\bf Broader impacts}
    \item[] Question: Does the paper discuss both potential positive societal impacts and negative societal impacts of the work performed?
    \item[] Answer: \answerYes{} %
    \item[] Justification: Appendix H discusses the benefits of testing models before they are used for control and the risk of reading a simulator-based certificate as a guarantee about a physical plant.
    
\item {\bf Safeguards}
    \item[] Question: Does the paper describe safeguards that have been put in place for responsible release of data or models that have a high risk for misuse (e.g., pretrained language models, image generators, or scraped datasets)?
    \item[] Answer: \answerNA{} %
    \item[] Justification: The paper releases small dynamics models of two simulators and evaluation code, which carry no particular risk of misuse.

\item {\bf Licenses for existing assets}
    \item[] Question: Are the creators or original owners of assets (e.g., code, data, models), used in the paper, properly credited and are the license and terms of use explicitly mentioned and properly respected?
    \item[] Answer: \answerYes{} %
    \item[] Justification: TORAX is cited and used under its open-source licence (Apache 2.0); all other code is our own.

\item {\bf New assets}
    \item[] Question: Are new assets introduced in the paper well documented and is the documentation provided alongside the assets?
    \item[] Answer: \answerYes{} %
    \item[] Justification: The released code, the reactor simulator and the result manifest are documented in the repository.

\item {\bf Crowdsourcing and research with human subjects}
    \item[] Question: For crowdsourcing experiments and research with human subjects, does the paper include the full text of instructions given to participants and screenshots, if applicable, as well as details about compensation (if any)? 
    \item[] Answer: \answerNA{} %
    \item[] Justification: The paper involves neither crowdsourcing nor research with human subjects.
    \item[] Guidelines:
    \begin{itemize}
        \item The answer NA means that the paper does not involve crowdsourcing nor research with human subjects.
        \item Including this information in the supplemental material is fine, but if the main contribution of the paper involves human subjects, then as much detail as possible should be included in the main paper. 
        \item According to the ICWM Code of Ethics, workers involved in data collection, curation, or other labor should be paid at least the minimum wage in the country of the data collector. 
    \end{itemize}

\item {\bf Institutional review board (IRB) approvals or equivalent for research with human subjects}
    \item[] Question: Does the paper describe potential risks incurred by study participants, whether such risks were disclosed to the subjects, and whether Institutional Review Board (IRB) approvals (or an equivalent approval/review based on the requirements of your country or institution) were obtained?
    \item[] Answer: \answerNA{} %
    \item[] Justification: The paper involves neither crowdsourcing nor research with human subjects.
    \item[] Guidelines:
    \begin{itemize}
        \item The answer NA means that the paper does not involve crowdsourcing nor research with human subjects.
        \item Depending on the country in which research is conducted, IRB approval (or equivalent) may be required for any human subjects research. If you obtained IRB approval, you should clearly state this in the paper. 
        \item We recognize that the procedures for this may vary significantly between institutions and locations, and we expect authors to adhere to the ICWM Code of Ethics and the guidelines for their institution. 
        \item For initial submissions, do not include any information that would break anonymity (if applicable), such as the institution conducting the review.
    \end{itemize}

\item {\bf Declaration of LLM usage}
    \item[] Question: Does the paper describe the usage of LLMs if it is an important, original, or non-standard component of the core methods in this research? Note that if the LLM is used only for writing, editing, or formatting purposes and does not impact the core methodology, scientific rigorousness, or originality of the research, declaration is not required.
    \item[] Answer: \answerNA{} %
    \item[] Justification: Language models are not a component of the methods studied in this paper.
    \item[] Guidelines:
    \begin{itemize}
        \item The answer NA means that the core method development in this research does not involve LLMs as any important, original, or non-standard components.
        \item Please refer to the ICWM LLM policy (as published by the ICWM organizers) for what should or should not be described.
    \end{itemize}

\end{enumerate}

\end{document}